\documentclass[letterpaper]{article} 
\usepackage[preprint]{aaai2027}
\copyrighttext{%
    \vphantom{Ag}\\
    \vphantom{Ag}\\
    \vphantom{Ag}
}
\usepackage[hyphens]{url}  
\usepackage{graphicx} 
\usepackage{natbib}  
\usepackage{caption} 
\usepackage{amsmath}
\usepackage{amssymb}

\usepackage{booktabs}

\title{Aero3R: Geo-Visibility-Aware Context Construction for Reliable Large-Scale UAV Reconstruction}
\author{
    Wenjie Wang\textsuperscript{\rm 1}\equalcontrib,
    Wenbo Zhang\textsuperscript{\rm 1}\equalcontrib,
    Yunzhi Zhuge\textsuperscript{\rm 1},
    Ping Hu\textsuperscript{\rm 2},
    Dong Wang\textsuperscript{\rm 1},
    Lu Zhang\textsuperscript{\rm 1}\corresponding 
}
\affiliations{
    \textsuperscript{\rm 1}Dalian University of Technology\\
    \textsuperscript{\rm 2}VinUniversity\\
    \{wenjiewang, zwbo\}@mail.dlut.edu.cn, zhangluu@dlut.edu.cn
}

\begin{document}

\maketitle

\begin{abstract}
Recent feed-forward visual geometry models provide a promising alternative for efficient reconstruction from large-scale collections of uncalibrated UAV images. However, existing scaling strategies mainly focus on reducing the computational cost of global multi-view reasoning or decomposing image collections into smaller subsets, while ensuring the geometric coherence of the resulting inference contexts remains challenging, especially for complex UAV scenarios.
To address this issue, we propose Aero3R, a geo-visibility-aware context construction framework for scalable UAV reconstruction. Aero3R estimates geo-visibility relationships among unordered UAV observations by jointly exploiting geographic priors and visual evidence, and organizes them into coherent, capacity-bounded inference contexts. These contexts are independently reconstructed using frozen feed-forward geometry models and subsequently integrated through shared observations for global assembly. Without modifying the underlying reconstruction backbone or requiring additional training, Aero3R enables scalable inference while improving the geometric consistency of local reconstructions.
Extensive experiments on three UAV reconstruction benchmarks demonstrate that Aero3R consistently improves reconstruction quality across different feed-forward geometry backbones and enables scalable reconstruction of large image collections.
\end{abstract}

\begin{links}
    \link{Code}{https://github.com/awwwja/Aero3R}
\end{links}

\begin{figure*}[!t]
    \centering
    \includegraphics[width=\textwidth]{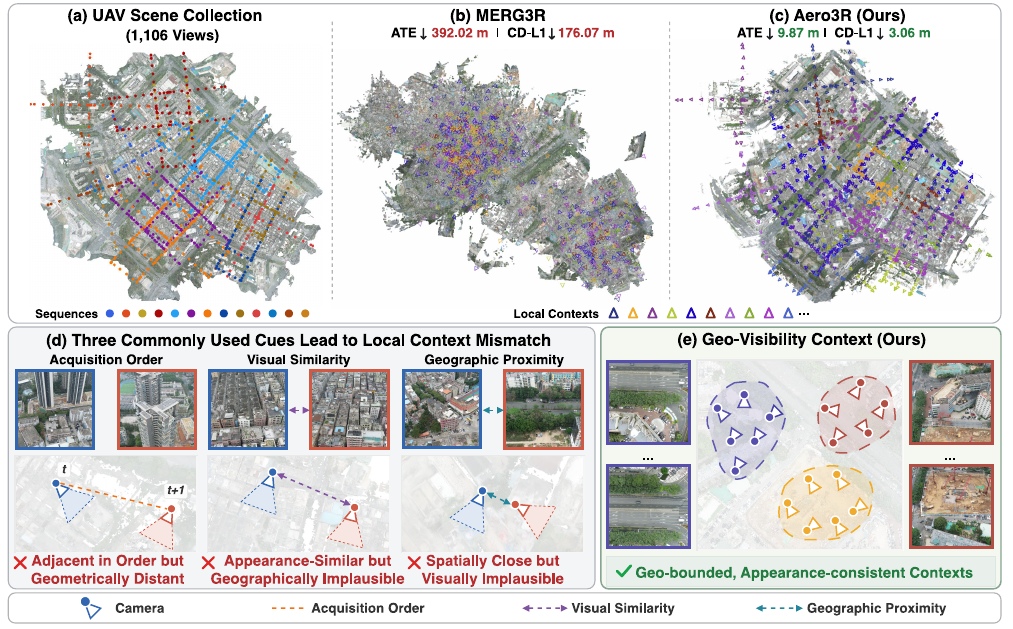}
    \caption{Local context mismatch and Aero3R's geo-visibility-aware context construction on the 1,106-view LFLS scene. (a) UAV image collection and registered LiDAR ground truth, where colors denote acquisition sequences. (b) MERG3R~\cite{merg3r} maps images to a 1D visual ordering but produces fragmented geometry. (c) Aero3R recovers a globally consistent reconstruction. (d) Relying on acquisition order, visual similarity, or geographic proximity alone causes local context mismatch. (e) Aero3R integrates geographic priors and visual evidence to model geo-visibility relationships and form coherent, capacity-bounded inference contexts. Camera colors in (b) and (c) denote context assignments. ATE and CD-$L_1$ are in meters.}
    \label{fig:teaser}
\end{figure*}

\section{Introduction}
Large-scale Unmanned Aerial Vehicle (UAV) surveys routinely collect hundreds or thousands of high-resolution images over extensive areas, making conventional Structure-from-Motion (SfM) and Multi-View Stereo (MVS) reconstruction costly. Recent feed-forward visual geometry models~\cite{vggt,pi3,mapanything,da3} offer a promising alternative by predicting camera parameters and dense scene structure from uncalibrated images. Such models are attractive for UAV collections requiring frequent updates and high-throughput reconstruction~\cite{uavff3d}. However, the global multi-view reasoning used by these models becomes expensive in memory and computation as the number of views grows, making full-collection inference impractical for large-scale UAV reconstruction.

Existing approaches address this scalability bottleneck along three directions. Model-level approaches reduce multi-view aggregation cost through token merging, descriptor compression, or efficient attention mechanisms~\cite{fastvggt,litevggt,flashvggt}. Stateful incremental approaches~\cite{cut3r,streamvggt} process observations progressively by maintaining persistent representations through recurrent states, causal attention, or test-time-adapted memory~\cite{ttt3r,vggt-ttt}. Although effective, these approaches mainly reduce global multi-view reasoning cost while still relying on information propagation across the entire image collection.

A complementary direction is local-to-global reconstruction~\cite{vggtlong,vggtslam,swiftvggt,svggt,merg3r}, where a large image collection is decomposed into bounded subsets, reconstructed independently, and subsequently assembled into a unified scene. This paradigm explicitly introduces scene-level organization, enabling bounded memory consumption and parallel inference. However, its effectiveness depends on whether the constructed local contexts accurately capture underlying geometric relationships among observations, which is challenging for large-scale UAV collections.

Existing local-to-global pipelines do not explicitly account for these UAV-specific acquisition characteristics. Consequently, the constructed local contexts may fail to reflect the underlying multi-view geometry, a problem we term \emph{local context mismatch}.
As illustrated in Figure~\ref{fig:teaser}, a context may include views with insufficient overlap or exclude co-visible observations required for reliable reconstruction. Such mismatches mainly arise from the limitations of commonly used construction cues: (i) acquisition order becomes unreliable under UAV turns, repeated passes, and multi-flight capture; (ii) visual similarity may associate geographically distant regions with repetitive aerial appearance; and (iii) geographic proximity does not guarantee shared visibility under variations in UAV heading, altitude, or viewing direction. Since context construction precedes geometry inference, an incoherent group can directly lead to inaccurate camera estimates and inconsistent scene structures, compromising subsequent global alignment and overall reconstruction quality.

To address this problem, we propose Aero3R, a geo-visibility-aware context construction framework for large-scale UAV reconstruction. Different from existing local-to-global strategies that organize subsets primarily from temporal order or visual similarity, Aero3R focuses on constructing geometrically coherent inference contexts before geometry estimation. The key idea is that reliable reconstruction requires not only bounded computation but also appropriate multi-view evidence within each context.
To achieve this goal, Aero3R introduces a geo-visibility-aware context construction strategy that models and organizes the geometric relationships among unordered UAV observations. Specifically, Geo-Visibility Relation Modeling integrates geographic priors and visual evidence to identify observations that are both spatially plausible and likely to share scene content, providing a more reliable representation of UAV scene relationships. Based on these relations, Geo-Visibility Context Formation organizes observations into capacity-bounded and overlapping contexts, preserving sufficient geometric evidence while maintaining computational efficiency. Finally, Context-Aware Reconstruction and Assembly performs independent local inference with frozen feed-forward geometry models and integrates local predictions through shared observations for globally consistent reconstruction. By improving the quality of local contexts while bounding context size, Aero3R enables effective large-scale UAV reconstruction.

Our contributions are summarized as follows:

\begin{itemize}
    \item We identify and characterize \emph{local context mismatch} as an underexplored challenge in scalable local-to-global feed-forward UAV reconstruction, where unreliable context construction produces incoherent local reconstructions and degrades global reconstruction quality.

    \item We propose Aero3R, a geo-visibility-aware framework that models UAV geometric relationships, organizes observations into coherent and capacity-bounded contexts, and enables reliable local-to-global reconstruction without modifying the underlying geometry backbone.

    \item We conduct extensive experiments on public UAV reconstruction benchmarks demonstrating consistent improvements across different frozen feed-forward geometry models and reliable scaling to large image collections.
\end{itemize}

\section{Related Work}
\paragraph{Structure-from-Motion (SfM).} SfM estimates camera poses and sparse geometry through incremental~\cite{colmap} or global pipelines~\cite{glomap}, while graph-based SfM~\cite{hierarchical_sfm,csfm,graphsfm} partitions view graphs into submodels for independent reconstruction and merging. For large-scale UAV collections, approximate camera locations and acquisition metadata have further been used to restrict image matching and organize parallel reconstruction~\cite{parallel_sfm_Jiang,parallel_sfm_Bao,anchorfree_sfm}.

\paragraph{Feed-Forward Visual Geometry Models.} Recent feed-forward visual geometry models infer camera motion and dense scene structure directly from RGB inputs. DUSt3R~\cite{dust3r} and MASt3R~\cite{mast3r} formulate pairwise reconstruction through point maps and learned matching descriptors. VGGT~\cite{vggt} extends this to unordered multi-view inputs, jointly predicting camera parameters, depth, point maps, tracks, and confidence in one pass, followed by $\pi^3$~\cite{pi3}, Depth Anything 3~\cite{da3}, MapAnything~\cite{mapanything}, and VGGT-$\Omega$~\cite{omega}. Although these models achieve strong reconstruction accuracy with efficient feed-forward inference, multi-view aggregation becomes increasingly memory- and computation-intensive as the number of input views grows.

\paragraph{Scaling Feed-Forward Visual Geometry Models.}
Recent studies scale feed-forward visual geometry models through different strategies. Model-level approaches reduce multi-view aggregation cost via token merging, sparse attention, or descriptor compression~\cite{fastvggt,litevggt,flashvggt}, while stateful incremental methods maintain scene information across sequences via recurrent states, causal attention, or test-time adaptation~\cite{cut3r,streamvggt,ttt3r}.
In contrast, local-to-global methods decompose large image collections into smaller units. VGGT-Long~\cite{vggtlong} constructs local inputs based on temporal adjacency, S-VGGT~\cite{svggt} builds subscenes from feature-derived graphs linked by shared reference frames, and MERG3R~\cite{merg3r} maps unordered images to a visually ordered 1D sequence of overlapping chunks with optional global refinement. However, relying on temporal continuity or visual organization may not reflect geometric relations under complex UAV acquisition patterns and viewpoint changes. Aero3R addresses this limitation by coupling geographic gating with visual affinity to construct coherent, capacity-bounded contexts linked by shared anchors for large-scale scenes.

\section{Method}
\begin{figure*}[t]
      \centering
      \includegraphics[width=\textwidth]
      {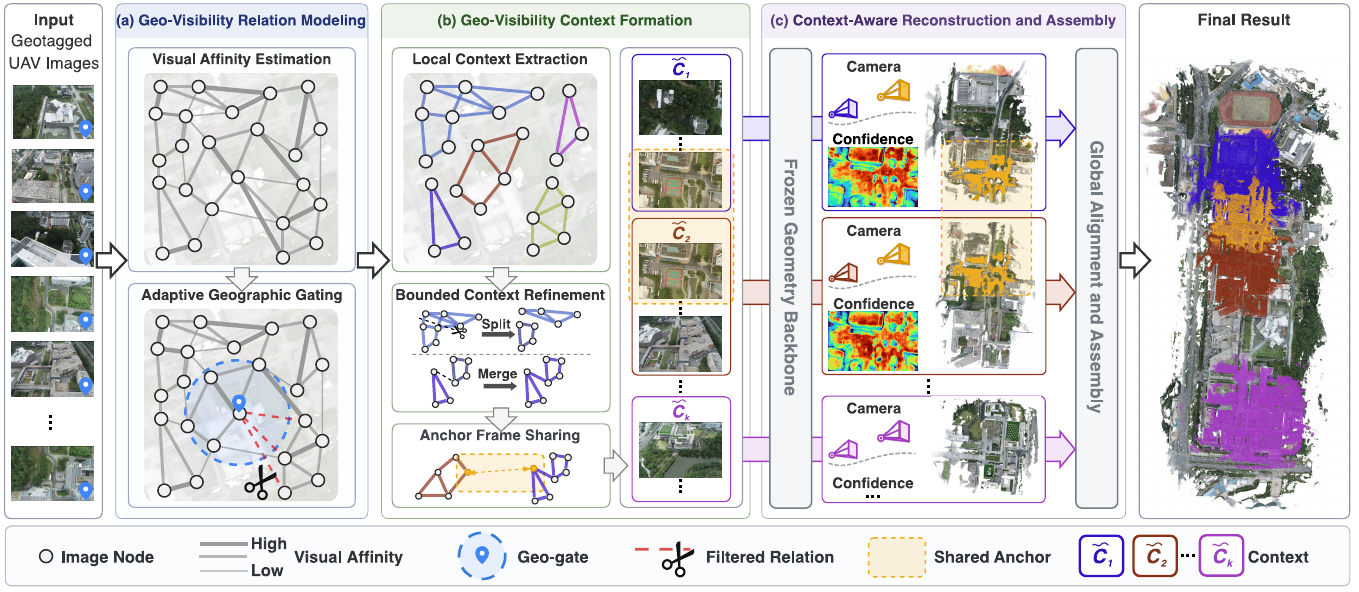}
      \caption{Overview of Aero3R. Given a collection of geotagged UAV images,
      (a) Geo-Visibility Relation Modeling combines visual affinity with adaptive geographic gating to identify spatially plausible, potentially co-visible observations.
      (b) Geo-Visibility Context Formation extracts coherent local contexts, refines them under a fixed image budget, and shares anchor frames to establish cross-context overlap.
      (c) A frozen geometry backbone independently reconstructs the overlapping contexts, and shared anchor frames support global alignment and assembly of the local predictions into a globally consistent reconstruction.}
      \label{fig:framework}
  \end{figure*}

In this paper, we propose Aero3R, a training-free local-to-global framework that addresses large-scale UAV reconstruction through geo-visibility-aware context construction. 
As illustrated in Figure~\ref{fig:framework},
given an unordered UAV image collection
$\mathcal{I}=\{I_i\}_{i=1}^{N}$ and its horizontal geotag coordinates
$\mathcal{P}=\{p_i\in\mathbb{R}^{2}\}_{i=1}^{N}$,
Aero3R proceeds in three stages.
First, {Geo-Visibility Relation Modeling} estimates potential
co-visibility relationships among observations by combining visual affinity
with adaptive geographic constraints.
Second, {Geo-Visibility Context Formation} converts these relations into
bounded reconstruction contexts with sufficient internal coherence and
cross-context overlap.
Finally, {Context-Aware Reconstruction and Assembly} independently
reconstructs each context using a frozen feed-forward geometry model and
integrates local predictions through anchor-guided global alignment.
The geographic prior is only used for context organization and does not modify
the underlying geometry model or the alignment objective.

\subsection{Geo-Visibility Relation Modeling}
\label{sec:graph}

Reliable context construction requires identifying observations that provide complementary geometric evidence before performing reconstruction.
However, true geometric visibility relationships are unavailable at this stage.
Moreover, commonly used cues such as acquisition order, visual similarity, or
geographic proximity can produce unreliable associations in large-scale UAV
collections.
To address this issue, Aero3R combines visual affinity and adaptive geographic
gating. Visual affinity provides evidence about whether two images may observe
shared scene content, while geographic gating removes spatially implausible
associations. The resulting sparse geo-visibility relation structure provides a
scene-level representation of potential co-visibility and serves as the basis
for subsequent context formation.

\paragraph{Visual Affinity Estimation.}
We first estimate appearance-based relationships between UAV observations.
For each image $I_i$, patch-level features extracted from a frozen DINOv3
encoder~\cite{dinov3} are aggregated into an $\ell_2$-normalized VLAD descriptor
$\mathbf{v}_i$.
Compared with a single global representation, VLAD preserves the distribution of local visual patterns, improving robustness to viewpoint variations and repetitive structures in aerial imagery.
The visual affinity between two images $I_i$ and $I_j$ is defined as
\begin{equation}
s_{ij}=\mathbf{v}_{i}^{\top}\mathbf{v}_{j}.
\end{equation}
A higher affinity score indicates stronger visual evidence that the two images
may share scene content.

\paragraph{Adaptive Geographic Gating.}
Although visual similarity provides useful scene correspondence cues, aerial imagery often contains repetitive structures that lead to distant false associations. UAV geotags offer a crucial spatial prior to resolve such visual ambiguities. Driven by this prior, we propose an adaptive gating strategy based on spatial point density, in contrast to a rigid fixed radius.
We first compute the bounding box area $A_{\mathcal{P}}$ from geotag coordinates $\mathcal{P}$:
\begin{equation}
A_{\mathcal{P}}
=
\bigl(\max_i p_{i,x}\!-\!\min_i p_{i,x}\bigr)
\bigl(\max_i p_{i,y}\!-\!\min_i p_{i,y}\bigr).
\end{equation}
Treating $N/A_{\mathcal{P}}$ as the overall spatial density, we set the gating radius $R$ for each image to expect $k_{\rho}$ neighboring images:
\begin{equation}
R=
\sqrt{
\frac{k_{\rho}A_{\mathcal{P}}}{\pi N}
},
\end{equation}
where $k_{\rho}$ is a tunable hyperparameter controlling neighborhood size. The geographic candidate set for image $I_i$ is then
\begin{equation}
\mathcal{N}^{\mathrm{geo}}_i
=
\left\{j\neq i \mid 
\|{p}_i-{p}_j\|_2\leq R\right\}.
\end{equation}
This adaptive formulation adjusts the gating radius across varying scene scales based on scene-level density while effectively filtering geographically implausible pairs.

\paragraph{Geo-Visibility Relation Encoding.}
We combine visual affinity with geographic plausibility to encode pairwise geo-visibility relations. For each image pair
$(I_i,I_j)$, its geo-visibility relation strength is defined as
\begin{equation}
a_{ij}
=
s_{ij}\,
\mathbf{1}\!\left[j\in\mathcal{N}^{\mathrm{geo}}_i\right]
\mathbf{1}\!\left[s_{ij}\geq\tau\right],
\end{equation}
where $\tau$ is the visual-affinity threshold and $\mathbf{1}[\cdot]$ denotes the indicator function. Geographic gating rejects distant lookalikes, visual thresholding filters nearby views without shared content, and $s_{ij}$ encodes relation strength.

Collecting these pairwise strengths yields $\mathbf{A}=[a_{ij}]\in\mathbb{R}^{N\times N}$, a sparse symmetric matrix that encodes the scene-level geo-visibility relations used for subsequent context formation.

\subsection{Geo-Visibility Context Formation}
\label{sec:chunk}

The encoded geo-visibility relations are used to construct local reconstruction contexts with three desired properties: (1) strong internal relation, (2) bounded
context size, and (3) sufficient
overlap between neighboring contexts for global alignment.
We first extract coherent contexts from the relation graph, then refine
them under the inference budget, and finally share
anchor frames across neighboring contexts.

\paragraph{Local Context Extraction.}
We identify initial local contexts by partitioning the encoded geo-visibility relations. Treating $\mathbf{A}$ as the relation matrix over the images, we apply the Louvain community-detection algorithm~\cite{louvain} with resolution parameter $\gamma$:
\begin{equation}
\Pi^{(0)}
=
\operatorname{Louvain}(\mathbf{A};\gamma)
=
\left\{\mathcal{C}_k\right\}_{k=1}^{K_0},
\end{equation}
where $\mathcal{C}_k$ denotes the $k$-th detected image community, and the cluster count $K_0$ is automatically determined by Louvain. The resolution parameter $\gamma$ controls the partition granularity. The resulting partition favors contexts with stronger internal geo-visibility relations than external connections and provides the initialization for subsequent refinement.

\begin{table*}[!t]
    \centering
    {\small
    \setlength{\tabcolsep}{1.5pt}
    \begin{tabular*}{\textwidth}{@{\extracolsep{\fill}}l r rrrr rrrr rrrr@{}}
        \toprule
        & & \multicolumn{4}{c}{GauUscene [$T$:m, $R$:$^\circ$]} &
        \multicolumn{4}{c}{UrbanScene3D [$T$:n.u., $R$:$^\circ$]} &
        \multicolumn{4}{c}{UseGeo [$T$:m, $R$:$^\circ$]} \\
        \cmidrule(lr){3-6}\cmidrule(lr){7-10}\cmidrule(lr){11-14}
        Method & Succ. & ATE$\downarrow$ & ARE$\downarrow$ & RTE$\downarrow$ & RRE$\downarrow$ &
        ATE$\downarrow$ & ARE$\downarrow$ & RTE$\downarrow$ & RRE$\downarrow$ &
        ATE$\downarrow$ & ARE$\downarrow$ & RTE$\downarrow$ & RRE$\downarrow$ \\
        \midrule
        \multicolumn{14}{l}{\emph{Full-collection}} \\
        VGGT & 8/13 &
        224.95 & 48.90 & 200.17 & 50.27 & \multicolumn{4}{c}{OOM} &
        68.79 & 9.35 & 66.41 & 7.58 \\
        VGGT-$\Omega$ & 7/13 &
        \underline{23.51} & \underline{4.09} & \underline{27.07} & \underline{4.97} & \multicolumn{4}{c}{OOM} &
        \underline{8.70} & \underline{2.74} & \textbf{12.32} & \underline{3.53} \\
        \midrule
        \multicolumn{14}{l}{\emph{Model-level}} \\
        FastVGGT & 9/13 &
        328.89 & 132.30 & 341.31 & 103.80 & \multicolumn{4}{c}{OOM} &
        144.97 & 135.09 & 206.39 & 133.34 \\
        FlashVGGT & 9/13 &
        179.23 & 27.47 & 164.22 & 33.03 & \multicolumn{4}{c}{OOM} &
        76.71 & 9.67 & 67.20 & 9.12 \\
        \midrule
        \multicolumn{14}{l}{\emph{Stateful incremental}} \\
        StreamVGGT & 5/13 &
        186.41 & 23.42 & 175.44 & 24.74 & \multicolumn{4}{c}{OOM} &
        109.09 & 55.69 & 121.69 & 12.58 \\
        CUT3R & 10/13 &
        328.27 & 98.44 & 345.40 & 69.22 & \multicolumn{4}{c}{OOM} &
        137.63 & 109.36 & 183.56 & 91.79 \\
        \midrule
        \multicolumn{14}{l}{\emph{Local-to-global}} \\
        VGGT-Long & 13/13 &
        182.97 & 32.45 & 168.72 & 29.93 & 0.2668 & 17.86 & 0.1720 & 9.62 &
        72.41 & 40.90 & 101.95 & 64.39 \\
        VGGT-SLAM & 13/13 &
        271.34 & 71.11 & 303.82 & 57.44 & 0.1192 & 11.47 & 0.1435 & 14.02 &
        116.98 & 16.80 & 140.62 & 14.02 \\
        SwiftVGGT & 13/13 &
        200.89 & 45.14 & 186.27 & 39.09 & 0.1848 & 12.10 & 0.1202 & 10.06 &
        67.36 & 20.42 & 84.39 & 25.27 \\
        S-VGGT & 9/13 &
        166.71 & 23.29 & 153.56 & 29.21 & \multicolumn{4}{c}{FAIL} &
        62.36 & 9.10 & 53.22 & 7.77 \\
        MERG3R$_{\mathrm{VGGT}}$ & 13/13 &
        237.27 & 54.25 & 236.49 & 49.52 & 0.2123 & 40.17 & 0.1707 & 45.17 &
        74.49 & 15.75 & 78.19 & 16.17 \\
        MERG3R$_{\mathrm{VGGT}-\Omega}$ & 13/13 &
        80.87 & 11.91 & 77.24 & 15.09 & 0.1396 & 15.04 & 0.1418 & 19.89 &
        11.31 & \textbf{2.71} & 14.87 & 3.86 \\
        \cmidrule(lr){1-14}
        Aero3R$_{\mathrm{VGGT}}$ & 13/13 &
        41.48 & 6.02 & 46.65 & 7.97 & \underline{0.0282} & \underline{2.95} & \underline{0.0305} & \underline{3.23} &
        42.38 & 7.55 & 42.77 & 3.86 \\
        Aero3R$_{\mathrm{VGGT}-\Omega}$ & 13/13 &
        \textbf{6.79} & \textbf{1.43} & \textbf{9.53} & \textbf{1.70} &
        \textbf{0.0117} & \textbf{1.23} & \textbf{0.0132} & \textbf{1.38} &
        \textbf{7.11} & 4.18 & \underline{13.53} & \textbf{2.33} \\
        \bottomrule
    \end{tabular*}}
    \caption{Camera pose estimation on three UAV datasets. Results are macro-averaged over successfully reconstructed scenes. Succ. denotes successful/total scenes. Best results are shown in bold and second-best results are underlined. FAIL denotes reconstruction failure, while OOM denotes out-of-memory.}
    \label{tab:main-pose}
\end{table*}

\paragraph{Bounded Context Refinement.}
As the extracted contexts $\mathcal{C}_k$ in $\Pi^{(0)}$ vary substantially in size, we refine them into capacity-bounded base contexts while preserving strong internal geo-visibility relations. For undersized contexts, we merge each with relation-connected candidates ranked by geo-visibility strength. Within oversized contexts, we construct maximum spanning trees and recursively remove weak edges to obtain approximately balanced subcontexts within the image budget. 
A final capacity-aware merging step absorbs any remaining undersized contexts without violating the size limit. 
The resulting $K$ refined contexts are denoted by $\Pi=\{\mathcal{C}_k\}_{k=1}^{K}$.

\paragraph{Anchor Frame Sharing.}
Although the refined contexts satisfy the image budget, they may lack sufficient overlap for reliable cross-context alignment. Two contexts are considered neighboring when at least one encoded geo-visibility relation connects images across them. For each pair of neighboring contexts, we select boundary frames according to geographically gated cross-context visual affinity and share them bidirectionally within a per-context anchor budget.

This process yields overlapping contexts $\{\widetilde{\mathcal{C}}_k\}_{k=1}^{K}$, with $\mathcal{C}_k\subseteq\widetilde{\mathcal{C}}_k$. Shared anchor frames are independently reconstructed in multiple local coordinate frames and provide correspondences for subsequent alignment.

\subsection{Context-Aware Reconstruction and Assembly}
\label{sec:align}

The overlapping contexts $\{\widetilde{\mathcal{C}}_k\}_{k=1}^{K}$ are independently reconstructed with a frozen feed-forward geometry model. Shared anchor frames then provide dense correspondences for estimating transformations between neighboring contexts, enabling global assembly into a unified coordinate system.

\paragraph{Local Context Inference.}
For each context $\widetilde{\mathcal{C}}_k$, the frozen geometry model $\mathcal{F}$ predicts camera parameters $\boldsymbol{\Theta}_k$, along with depth maps $\mathbf{D}_k$ and per-pixel confidence maps $\mathbf{W}_k$:
\begin{equation}
\left(\boldsymbol{\Theta}_k,\mathbf{D}_k,\mathbf{W}_k\right) = \mathcal{F}\!\left(\widetilde{\mathcal{C}}_k\right).
\end{equation}
These predictions establish an independent local 3D reconstruction within the frame of $\widetilde{\mathcal{C}}_k$.

\paragraph{Global Alignment and Assembly.}
For neighboring contexts, each shared anchor is the same image reconstructed independently in both contexts. Corresponding pixels therefore provide direct matches, whose back-projections yield dense 3D correspondences between the two local frames. We retain correspondences supported by both normalized confidence maps and initialize their weights using the geometric mean of the two confidence scores. Since local reconstructions have independent coordinate frames and scales, we estimate each relative $\mathrm{Sim}(3)$ transformation using IRLS with weighted Umeyama updates.

The pairwise transformations form a context-overlap graph weighted by the numbers of shared anchor frames. We construct a maximum spanning tree, select the context with the largest weighted degree as the root, and compose transformations along the tree. Finally, all camera poses and confidence-filtered geometry are transformed into the root frame to produce the global reconstruction.

\begin{figure}[!t]
    \centering
    \includegraphics[width=\columnwidth]{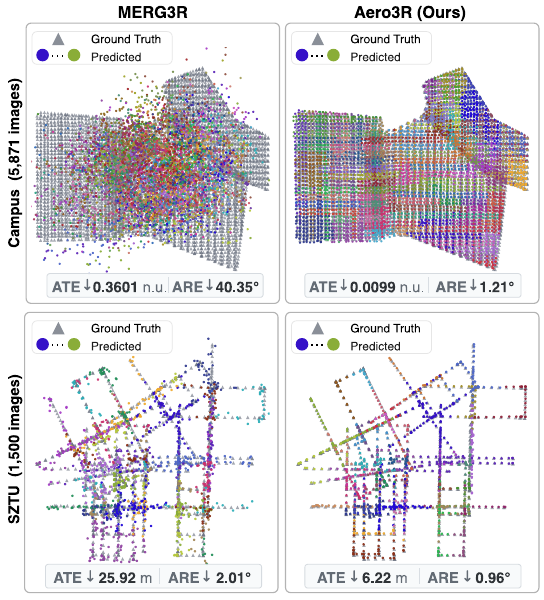}
    \caption{Qualitative comparison of camera pose estimation on UrbanScene3D Campus and GauUscene SZTU. Columns show MERG3R (VGGT-$\Omega$) and Aero3R (VGGT-$\Omega$). ATE is reported in normalized ground-truth units for Campus and meters for SZTU, and ARE is in degrees.}
    \label{fig:qualitative-pose}
\end{figure}

\section{Experiments}
\label{sec:experiments}

\subsection{Experimental Setup}

\paragraph{Datasets and Metrics.} 
We evaluate Aero3R on three public benchmarks:
GauUscene~\cite{gauuscene} (7 scenes),
UrbanScene3D~\cite{urbanscene3d} (3 scenes), and
UseGeo~\cite{usegeo} (3 scenes), covering diverse campus, residential, and urban UAV environments.

GauUscene and UseGeo provide metric camera poses and registered LiDAR point clouds, enabling quantitative evaluation of both camera poses and geometry. UrbanScene3D provides camera poses but no registered LiDAR, so we evaluate poses quantitatively and geometry qualitatively.

Camera trajectories are aligned with ground truth using a reflection-free
$\mathrm{Sim}(3)$ transformation and evaluated by ATE, ARE, RTE, and RRE
with $\Delta=100$ for relative metrics.
For geometry evaluation, we transform predicted point clouds using the pose
alignment without ICP refinement and report accuracy, completeness, and
symmetric Chamfer-$L_1$ based on nearest-neighbor distances.

\paragraph{Baselines.} We compare Aero3R with 11 representative feed-forward geometry approaches, including VGGT~\cite{vggt}, VGGT-$\Omega$~\cite{omega}, FastVGGT~\cite{fastvggt}, FlashVGGT~\cite{flashvggt}, StreamVGGT~\cite{streamvggt}, CUT3R~\cite{cut3r}, VGGT-Long~\cite{vggtlong}, VGGT-SLAM~\cite{vggtslam}, SwiftVGGT~\cite{swiftvggt}, S-VGGT~\cite{svggt}, and MERG3R~\cite{merg3r}. 

\paragraph{Implementation Details.} Geotags come from acquisition metadata rather than ground-truth poses. We use a fixed set of context-construction parameters for all scenes: $k_{\rho}=35$, visual threshold $\tau=0.20$, Louvain resolution $\gamma=4.5$, and per-context caps of 123 base images and 25 shared anchors ($\le 148$ total), without global bundle adjustment. DINOv3 and all geometry backbones remain frozen throughout the experiments. All experiments are conducted on a single NVIDIA A800 GPU.

\subsection{Main Results}

\paragraph{Camera Pose Estimation.} 

Table~\ref{tab:main-pose} shows that, with the same VGGT-$\Omega$ backbone, Aero3R outperforms MERG3R on all four metrics on GauUscene and UrbanScene3D and on three of four metrics on UseGeo. The gains on GauUscene and UrbanScene3D are consistent with their multi-flight or pass-concatenated acquisitions and frequent overlap, for which a visually ordered one-dimensional sequence may not preserve geometric neighborhoods. 

UseGeo comprises single-flight sequences with limited overlap, where the benefit of context reorganization is smaller. Figure~\ref{fig:qualitative-pose} shows that Aero3R recovers camera layouts more consistent with the ground truth, whereas MERG3R exhibits substantial trajectory dispersion.

\begin{table}[!t]
    \centering
    {\small
    \setlength{\tabcolsep}{1.6pt}
    \begin{tabular}{@{}l *{3}{r} @{\hspace{3pt}} *{3}{r}@{}}
        \toprule
        &
        \multicolumn{3}{c}{GauUscene} &
        \multicolumn{3}{c}{UseGeo} \\
        \cmidrule(lr){2-4}
        \cmidrule(lr){5-7}

        Method &
        Acc.$\!\downarrow$ &
        Comp.$\!\downarrow$ &
        $\mathrm{CD}\!\downarrow$ &
        Acc.$\!\downarrow$ &
        Comp.$\!\downarrow$ &
        $\mathrm{CD}\!\downarrow$\\
        \midrule

        \multicolumn{7}{l}{\emph{Full-collection}} \\
        VGGT & 36.50 & 118.79 & 77.64 & 10.87 & 49.81 & 30.34  \\
        VGGT-$\Omega$ & \underline{4.43} & \underline{2.75} & \underline{3.59}  & 7.88 & 34.59 & 21.24  \\
        \midrule
        \multicolumn{7}{l}{\emph{Model-level}} \\
        FastVGGT  & 68.66 & 278.13 & 173.39  & 24.52 & 197.64 & 111.08  \\
        FlashVGGT & 18.60 & 38.32 & 28.46  & 8.22 & 38.73 & 23.48  \\
        \midrule
        \multicolumn{7}{l}{\emph{Stateful incremental}} \\
        StreamVGGT & 26.02 & 43.46 & 34.74  & 16.38 & 122.00 & 69.19  \\
        CUT3R & 50.27 & 148.14 & 99.20  & 24.45 & 165.43 & 94.94  \\
        \midrule
        \multicolumn{7}{l}{\emph{Local-to-global}} \\
        VGGT-Long & 29.52 & 56.87 & 43.19  & 12.50 & 64.10 & 38.30  \\
        VGGT-SLAM & 48.52 & 126.62 & 87.57  & 23.83 & 74.00 & 48.92  \\
        SwiftVGGT & 33.92 & 49.94 & 41.93  & 15.16 & 44.40 & 29.78 \\
        S-VGGT & 22.29 & 46.11 & 34.20 & 7.00 & \textbf{25.17} & \textbf{16.08} \\
        MERG3R$_{\mathrm{VGGT}}$ & 32.24 & 82.06 & 57.15 & 11.05 & 44.94 & 27.99 \\
        MERG3R$_{\mathrm{VGGT}-\Omega}$ & 13.93 & 42.65 & 28.29 & \underline{6.15} & 32.55 & 19.35 \\
        \cmidrule(lr){1-7}
        Aero3R$_{\mathrm{VGGT}}$ & 6.27 & 5.66 & 5.96 & 7.26 & 46.29 & 26.77 \\
        Aero3R$_{\mathrm{VGGT}-\Omega}$ & \textbf{3.47} & \textbf{2.28} & \textbf{2.87} & \textbf{4.74} & \underline{30.26} & \underline{17.50} \\
        \bottomrule
    \end{tabular}
    }
    \caption{Point-cloud reconstruction on two UAV datasets with registered LiDAR ground truth. Results are macro-averaged over the same successful scenes as in Table~\ref{tab:main-pose}. Best results are shown in bold and second-best results are underlined.}
    \label{tab:main-pointcloud}
\end{table}

\paragraph{Point-Cloud Reconstruction.} Table~\ref{tab:main-pointcloud} shows that Aero3R with VGGT-$\Omega$ achieves the best accuracy, completeness, and Chamfer-$L_1$ on GauUscene, as well as the best accuracy and second-best completeness and Chamfer-$L_1$ on UseGeo. With the same VGGT-$\Omega$ backbone, Aero3R outperforms MERG3R on all three metrics on both datasets. The larger advantage on GauUscene is consistent with its multi-flight acquisition, where geo-visibility-aware context construction preserves coherent local evidence for reconstruction and assembly. 

\begin{figure}[!t]
    \centering
    \includegraphics[width=\columnwidth]{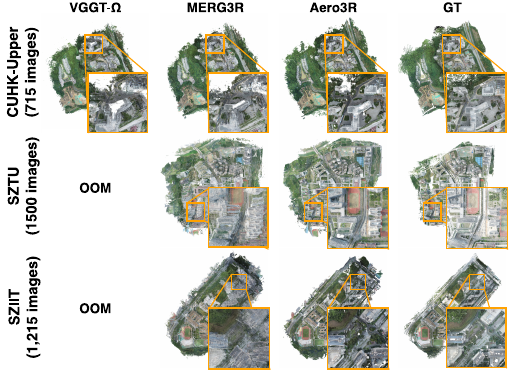}
    \caption{Qualitative comparison of point cloud reconstruction on three GauUscene scenes. 
    }
    \label{fig:qualitative-pointcloud}
\end{figure}

Figure~\ref{fig:qualitative-pointcloud} shows qualitative comparisons on three GauUscene scenes, which further supports the quantitative results. While MERG3R exhibits visible ghosting and distorted local structures, Aero3R reconstructs all three scenes with clearer roads and buildings and closer agreement with the LiDAR ground truth, demonstrating improved scalability and geometric consistency.

\begin{figure}[!b]
    \centering
    \includegraphics[width=\columnwidth]{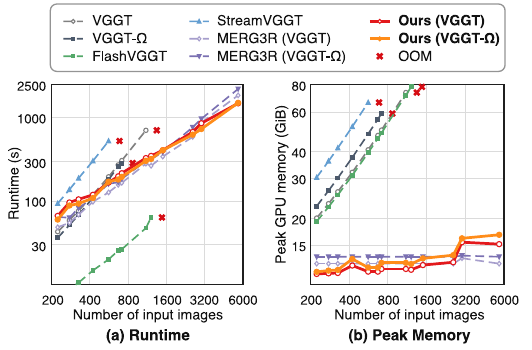}
    \caption{Efficiency and scalability across the 13 evaluation scenes ordered by image count: (a) runtime and (b) peak GPU memory.}
    \label{fig:main-efficiency}
\end{figure}

\paragraph{Efficiency and Scalability.} Figure~\ref{fig:main-efficiency} evaluates runtime and peak GPU memory across the 13 evaluation scenes ordered by image count. As the number of input images increases, direct VGGT variants, FlashVGGT, and StreamVGGT exhibit rapidly growing memory consumption and eventually encounter OOM. In contrast, Aero3R bounds peak memory through capacity-bounded local contexts and remains scalable to the largest setting with competitive runtime. At the largest input size, Aero3R uses slightly more peak memory than MERG3R due to its larger context cap, while achieving substantially better reconstruction quality.

\subsection{Analysis and Ablations}
\label{sec:ablations}
We conduct ablation studies on all seven GauUscene scenes. 

\paragraph{Context Formation Ablation.}
Table~\ref{tab:context-diagnostic} evaluates both alternative context formation strategies and the contribution of individual cues in our method, using the same frozen VGGT-$\Omega$ backbone. For strategy comparison, temporal windows follow acquisition order, while the two visual 1D baselines apply sliding windows and MERG3R-style cyclic interleaving, respectively. Geo-visibility outperforms all three alternatives, indicating that such prescribed one-dimensional organizations may fail to preserve geometric neighborhoods in multi-flight collections. For cue comparison, where only the initial-partition graph is varied under identical geotags, geographic proximity alone fails on CUHK-Upper and SZTU due to disconnected context-overlap graphs, whereas visual affinity alone remains inaccurate; combining both cues achieves full completion across all seven scenes with low pose error.

\begin{table}[!t]
    \centering
    {\small
    \setlength{\tabcolsep}{3.2pt}
    \begin{tabular}{lccc}
        \toprule
        Context variant & Succ. & ATE$\downarrow$ & RRE$\downarrow$ \\
        \midrule
         \multicolumn{4}{l}{\emph{Context formation strategies}} \\
          Acquisition-order windows & 7/7 & 77.53 & 4.24 \\
          Visual 1D + sliding & 7/7 & 106.27 & 13.27 \\
          Visual 1D + interleaving & 7/7 & 73.64 & 11.83 \\
          Geo-visibility contexts & 7/7 & \textbf{6.79} & \textbf{1.70} \\
          \midrule
          \multicolumn{4}{l}{\emph{Initial-partition cues}} \\
          Geographic proximity & 5/7 & 6.84 & 1.50 \\
          Visual affinity & 7/7 & 60.06 & 10.63 \\
          Geo-visibility contexts & 7/7 & \textbf{6.79} & 1.70 \\
        \bottomrule
    \end{tabular}}
    \caption{Context-formation ablation on GauUscene with frozen VGGT-$\Omega$ under the same context size caps. Succ. denotes successful/total scenes. ATE (m) and RRE ($^\circ$, $\Delta=100$) are macro-averaged over successful scenes.}
    \label{tab:context-diagnostic}
\end{table}

\paragraph{Component Ablation.}
Table~\ref{tab:component-ablation} further evaluates three key components under the same backbone and reconstruction settings. Without geo-visibility gating, visually similar but spatially distant images can be connected, reducing context coherence. Retaining the initial communities without bounded refinement degrades pose stability across scenes, while removing shared anchors disables cross-context alignment, leaving local reconstructions unaligned and causing severe global misalignment. These results support the complementary roles of relation gating, context refinement, and anchor-based global assembly.

\begin{table}[!t]
    \centering
    {\small
    \setlength{\tabcolsep}{3.5pt}
    \begin{tabular}{lccc}
        \toprule
        Component variant & ATE$\downarrow$ & RRE$\downarrow$ & CD-$L_1\downarrow$ \\
        \midrule
        Full model & \textbf{6.79} & \textbf{1.70} & \textbf{2.87} \\
        w/o Geographic Gating & 144.06 & 15.26 & 29.70 \\
        w/o Bounded Context Refinement & 7.51 & 1.73 & \textbf{2.87} \\
        w/o Shared Anchors & 345.69	 & 89.62 & 134.16 \\
        \bottomrule
    \end{tabular}}
    \caption{Component ablation on GauUscene with frozen VGGT-$\Omega$. ATE (m), RRE ($^\circ$, $\Delta=100$), and Chamfer-$L_1$ (m) are macro-averaged over all seven scenes.}
    \label{tab:component-ablation}
\end{table}

\section{Conclusion}
We presented Aero3R, a training-free geo-visibility-aware context construction framework for large-scale unordered UAV image collections. By combining geographic priors and visual evidence, Aero3R organizes observations into coherent, capacity-bounded contexts, reconstructs them using frozen feed-forward geometry models, and integrates the local predictions through shared observations. Experiments across three UAV benchmarks demonstrate consistent improvements in reconstruction quality while reliably scaling to large image collections.

Despite its effectiveness, Aero3R relies on approximate per-image horizontal geotags without downstream correction and does not explicitly model altitude, viewing direction, or occlusion. Extending geo-visibility context construction to geo-denied or more complex acquisition scenarios remains future work.

\section*{Acknowledgments}
This work was supported by the National Natural Science Foundation of China under Grants 62531022 and 62572093, and the Fundamental Research Funds for the Central Universities (DUT24RC(3)025).

\bibliography{references}

\end{document}